\documentclass[11pt]{article}
\usepackage[T1]{fontenc}
\usepackage{lmodern}
\usepackage[margin=1in]{geometry}
\usepackage{amsmath,amssymb,booktabs}
\usepackage{microtype}
\usepackage[hidelinks]{hyperref}
\title{Temporal Accuracy Changes and Prompt Sensitivity in Zero-Shot LLM Classifiers}
\author{Manisha Arora \and Siddarth Ranganathan \and Shrimanta Satpati}
\date{December 2026}

\begin{document}
\maketitle
\begin{abstract}
A later-to-earlier accuracy ratio, termed the Drift Responsiveness Score (DRS)
in this study, describes relative performance change, but
does not distinguish changing class proportions from changing performance
within classes. We study this distinction in zero-shot language-model
classification using existing predictions on HuffPost, Amazon reviews, Yelp,
and TweetTopic. We apply an established rate decomposition rather than propose
a new mathematical identity or a universal robustness score. Fourteen
dataset--model cells evaluated over fixed panels of three or four prompts show
that conclusions depend on the chosen prompt panel and on the interpretation
of the labels. Paired item bootstrap intervals have empirical null coverage
between 93.8\% and 96.6\% in simulations derived from the observed panels.
Controlled composition and conditional-prediction shifts expose an important
failure boundary: an explicit class-support screen rarely permits attribution
intervals for sparse-class TweetTopic samples, despite adequate coverage for
overall accuracy changes. A completed human audit further qualifies the
interpretation of TweetTopic degradation. The contribution is a bounded
empirical diagnostic study: accuracy ratios should be accompanied by absolute
performance, class-conditional analysis, prompt uncertainty, and explicit
support checks. This study does not establish causal mechanisms, intervention
benefit, or generalization to unseen prompt families.
\end{abstract}

\section{Introduction}
Temporal evaluation asks how the same classifier performs on examples from
different periods. An aggregate accuracy change can result from changing
class proportions, changing class-conditional prediction behavior, or both.
The distinction matters in topic classification and rating prediction:
an increased frequency of an easy class can improve accuracy without improving
performance on any individual class.

We use \emph{Drift Responsiveness Score} (DRS) as a descriptive name for the
standard later-to-earlier accuracy ratio; we do not propose a new metric.
A ratio exceeding
one represents relative improvement, not proof of adaptation or robustness.
In particular, a low-quality predictor can attain a high ratio. The ratio is
not rejected as a descriptive statistic; the problem is treating it as a
standalone model-ranking or explanatory quantity.

Our scope is deliberately narrow. We examine completed exploratory
classification experiments on four datasets and validate uncertainty and
support behavior with controlled simulations. We do not present independent
confirmatory replication, a new drift detector, or a successful adaptation
algorithm. The empirical contribution consists of (i) fixed-panel prompt
comparisons with item-paired uncertainty, (ii) controlled checks of a
class-composition decomposition, and (iii) explicit evidence about sparse
support and label sensitivity that limits its interpretation.

\section{Relationship to existing work}
The decomposition of an aggregate rate into composition and group-specific
rate differences is established. Kitagawa's rate decomposition
\cite{kitagawa} predates related regression decompositions commonly called
Oaxaca--Blinder. We use the class-specific rate setting directly and make no
claim to invent this algebra.

Distribution-shift decomposition (DISDE) \cite{disde} diagnoses performance
changes through feature distributions, conditional outcomes, and support.
Our class-level accounting is simpler and uses labels in both evaluation
windows; it does not reproduce DISDE's feature-level estimands or identify
the same mechanisms.
Black Box Shift Estimation (BBSE) \cite{bbse} estimates target label
proportions from predictions under label-shift and identifiability assumptions.
Those assumptions are stronger than the assumptions needed to compute an
observed accuracy decomposition. A descriptive class-composition term is
therefore not sufficient evidence that BBSE correction will help.

\section{Diagnostic quantities}
\subsection{Accuracy, ratios, and absolute usefulness}
Fix a classifier, prompt, and evaluation procedure. Let $p_{t,k}$ be the
proportion of class $k$ in window $t$, and let
$r_{t,k}=\Pr(\widehat{Y}=k\mid Y=k,t)$ be its recall.
Then
\begin{equation}
 A_t=\sum_{k=1}^{K}p_{t,k}r_{t,k},\qquad
 R=\mathrm{DRS}=\frac{A_1}{A_0}\quad(A_0>0).
\end{equation}
Unparseable outputs count as incorrect and remain in each denominator.
The ratio is undefined at $A_0=0$ and becomes unstable near zero.

For illustration, consider two classes with recalls $(0.9,0.6)$ that remain
fixed. Changing their proportions from $(0.5,0.5)$ to $(0.8,0.2)$ changes
accuracy from $0.75$ to $0.84$, giving $R=1.12$, without any recall improvement.
An input-independent predictor that always selects the first class has
accuracies $0.5$ and $0.8$ and ratio $1.6$. Its ratio is higher, yet its target
accuracy is lower ($0.80$ versus $0.84$).
This is an analytic example, not an experimental result.

\subsection{An explicit decomposition path}
Using source recalls for standardization gives
\begin{align}
 \Delta A &= A_1-A_0=C_0+W_1,\\
 C_0 &= \sum_k(p_{1,k}-p_{0,k})r_{0,k},\\
 W_1 &= \sum_k p_{1,k}(r_{1,k}-r_{0,k}).
\end{align}
Here $C_0$ is the composition contribution holding source recalls fixed,
and $W_1$ is the remaining within-class contribution using target weights.
This is the path used by the support-boundary simulations reported below.
An equally valid alternative is
\begin{equation}
 \Delta A=
 \underbrace{\sum_k(p_{1,k}-p_{0,k})r_{1,k}}_{C_1}
 +\underbrace{\sum_kp_{0,k}(r_{1,k}-r_{0,k})}_{W_0}.
\end{equation}
The difference between the two composition terms is
$I=\sum_k(p_{1,k}-p_{0,k})(r_{1,k}-r_{0,k})$.
Thus attributing the interaction to either component changes the reported
components while preserving the total. A symmetric allocation averages
the two paths. Comparisons must state their path, rather than silently mix them.

The terms are descriptive standardizations, not causal effects.
A within-class change may reflect vocabulary, subtopics, annotation,
selection, or other changes within a class. It does not establish that
$P(Y\mid X)$ changed. Likewise, stable recalls do not establish that the full
conditional distribution $P(X\mid Y)$ is stable.

\subsection{Support and complementary metrics}
Source recall for a class not observed in the source sample is not estimated.
If that class occurs in the target, assigning it a zero source recall invents
an unsupported counterfactual. Our boundary analysis marks the attribution
unavailable in that case. It also suppresses an interval when any bootstrap
draw needs such an unobserved source-class recall.

Balanced accuracy, $K^{-1}\sum_k r_{t,k}$ for a common supported class set,
removes direct class-prevalence weighting under fixed recalls. It is a useful
complement to ordinary accuracy, not a remedy for absent classes, annotation
differences, or unequal within-class difficulty. Macro-F1 is not generally
prevalence-independent because class precision depends on the class mix.

\section{Empirical protocol}
\subsection{Tasks and saved evaluation panels}
HuffPost uses the News Category Dataset \cite{misra}. We restrict the task to
eight categories: COMEDY, CRIME, ENTERTAINMENT, MEDIA, POLITICS, SPORTS,
WEIRD NEWS, and WORLD NEWS. The comparison uses earlier articles from
2016--2018 and later articles from 2019--September 2022. Restricting categories
reduces some taxonomy incompatibilities but does not prove label consistency.

Amazon uses the Amazon Reviews 2023 resource \cite{amazon} across Books,
Electronics, Home and Kitchen, and Clothing, Shoes and Jewelry.
The saved earlier sample spans 2019--2021 and the later sample
2022--March 2023. The five-way task predicts review rating using
sentiment-oriented label wording; ratings are not independently established
sentiment ground truth.
Yelp uses the Yelp Open Dataset \cite{yelp}, with a five-way review-rating
task comparing 2016 and 2020.
TweetTopic uses the single-label task associated with Twitter Topic
Classification \cite{tweet}. The six topics are arts and culture, business
and entrepreneurs, pop culture, daily life, sports and gaming, and science
and technology. The selected windows are December 2019--February 2020 and
March--May 2020. This calendar comparison alone does not identify an effect
of the pandemic.

We evaluate fixed, existing panels of 600 examples per window for HuffPost,
Amazon, and Yelp and 500 for TweetTopic. The four datasets contribute five,
three, three, and three model cells respectively (Table~\ref{tab:panels}).
The model panel is not balanced across datasets and is not a model leaderboard.
All cells use local zero-shot inference without task fine-tuning.
The prompts include the original wording, a paraphrase, and reversed label
order; the four-prompt panels additionally include a terse or star-rating
wording. Temperature is zero; implementations and generation limits differ
across tasks. Zero temperature does not establish cross-hardware reproducibility.

These are reused development datasets, not newly held-out confirmatory tests.
Within each dataset--model cell, prompt variants share the same items.
The selected TweetTopic panels are indexed subsets of an existing evaluation
pool, after a disjoint encoder-training subset was removed; they are not
uniform samples of all tweets in the period. Yelp panels are subsets of
yearly sampled review pools. We make no representative-population claim.
Amazon's original saved predictions do not preserve sufficient raw-output
provenance to distinguish legacy transport failures; this unresolved limitation
applies to all analyses using those predictions.

\subsection{Prompt-panel uncertainty}
For $J$ fixed prompts, the estimand is the average of the observed prompt
accuracies, $\overline{A}_t=J^{-1}\sum_j A_{t,j}$.
We report $\overline{A}_1-\overline{A}_0$; this is not an expectation over
unseen prompts. We independently resample items within each window while
preserving each item's correctness vector across prompts, using 5,000
bootstrap draws and pointwise 95\% percentile intervals.

For a simultaneous band across the observed prompts in a cell, the radius
is the 95th percentile of
$\max_j|\Delta A^*_{j}-\widehat{\Delta A}_{j}|$.
That band does not adjust across all dataset--model cells.
For a null check, we use 500 repeated simulations per cell with 999
bootstrap draws, sampling both windows from their pooled empirical
correctness-vector distribution. This assesses a specific empirical null,
not arbitrary dependence, annotation noise, or all possible drift processes.

\subsection{Controlled attribution and boundary checks}
Simulated populations are based on the saved original-prompt confusion
matrices, including an invalid-output column. Seven scenarios are evaluated:
no shift; prior-only shift; conditional-prediction shift; both; a
prediction-marginal-preserving error swap; rare source class; and absent
source class. Each cell uses 200 simulated source/target sample pairs and
499 bootstrap draws per pair, at both 95\% and 90\% interval levels.
Each simulated window contains 600 examples for HuffPost, Amazon, and
Yelp, or 500 examples for TweetTopic.

The prior shift allocates 25\% mass to the first class and distributes the
remaining 75\% according to the source prior. Conditional corruption mixes
90\% of the original conditional-prediction kernel with 10\% uniformly
distributed incorrect valid-class predictions. The error swap moves equal
mass from two diagonal cells to their cross-class errors, preserving predicted
label marginals while reducing accuracy. Rare/absent scenarios assign the
last source class mass 0.005/0, versus target mass 0.2.
Missing source kernels can be borrowed from pooled counts to define synthetic
truth, never to estimate an unobserved recall in a simulated source sample.
These tests check controlled prediction behavior and interval availability,
not realistic text generation or causal drift.

\section{Results}
\subsection{Observed prompt panels}
\begin{table}[t]
\centering
\small
\begin{tabular}{llrrrr}
\toprule
Dataset & Model tag & $A_0$ (\%) & $A_1$ (\%) & $\Delta$ (pp) & 95\% interval (pp)\\
\midrule
HuffPost & llama3.1:8b & 72.4 & 76.4 & +4.00 & [-0.38, +8.33] \\
HuffPost & llama3.2:3b & 48.2 & 54.4 & +6.17 & [+1.50, +10.71] \\
HuffPost & mistral:7b & 72.5 & 73.9 & +1.46 & [-2.88, +5.88] \\
HuffPost & qwen2.5:14b & 76.3 & 77.0 & +0.75 & [-3.79, +5.08] \\
HuffPost & qwen2.5:7b & 74.4 & 72.6 & -1.75 & [-6.42, +2.96] \\
Amazon & mistral:7b & 17.0 & 13.9 & -3.12 & [-6.88, +0.58] \\
Amazon & qwen2.5:14b & 40.5 & 38.8 & -1.75 & [-6.46, +2.92] \\
Amazon & qwen2.5:7b & 31.1 & 30.3 & -0.83 & [-5.42, +3.67] \\
Yelp & llama3.1:8b & 67.6 & 70.2 & +2.58 & [-1.54, +6.75] \\
Yelp & qwen2.5:14b & 62.6 & 64.7 & +2.04 & [-2.58, +6.42] \\
Yelp & qwen2.5:7b & 57.8 & 57.0 & -0.79 & [-5.54, +3.79] \\
TweetTopic & llama3.1:8b & 83.3 & 68.9 & -14.47 & [-19.07, -9.87] \\
TweetTopic & qwen2.5:14b & 84.9 & 72.4 & -12.53 & [-16.80, -8.07] \\
TweetTopic & qwen2.5:7b & 73.9 & 59.1 & -14.87 & [-19.80, -9.93] \\
\bottomrule

\end{tabular}
\caption{Change in accuracy averaged over the fixed prompt panel: four prompts
for every HuffPost, Amazon, and Yelp cell, and three for every TweetTopic cell. Intervals
pair items across prompts, not across time windows. Dataset-label scoring is
used throughout; the human-audit caveat is in Section~\ref{sec:audit}.
These exploratory intervals are pointwise and are not adjusted across the
14 dataset--model comparisons. Exclusion of zero should not be interpreted
as significance after paper-wide multiplicity correction.}
\label{tab:panels}
\end{table}

Table~\ref{tab:panels} reports all 14 selected cells. The TweetTopic
dataset-label accuracy changes are negative across all three models:
$-14.47$, $-12.53$, and $-14.87$ percentage points.
Each fixed-panel interval excludes zero, and each prompt's change is negative
under the within-cell simultaneous band. This supports consistency across
the observed prompt wordings, not consistency across alternative label
interpretations.

The HuffPost Llama 3.2 3B panel has a positive change of $6.17$ points,
with interval $[1.50,10.71]$. All ten other cell-level intervals include zero.
For that HuffPost model, individual prompt changes range from $-3.83$
to $+13.83$ points: a panel-average gain does not mean every prompt improves.
The dataset/model panels differ, so their intervals do not support direct
claims that one domain is intrinsically more robust than another.

The fixed-panel accuracy-difference intervals have empirical null coverage
0.938--0.966 across cells (nominal 0.95). Within-cell prompt-family false
alarm rates are 0.034--0.062. With 500 repetitions, sampling uncertainty
in these estimated rates is appreciable. These observations are a useful
sanity check, not a universal coverage guarantee.

\subsection{Attribution availability is a separate question}
\begin{table}[t]
\centering
\small
\begin{tabular}{lrrrrr}
\toprule
Dataset & Prior only & Conditional & Mixed & Rare source & Absent source\\
\midrule
Amazon & 100.0 & 100.0 & 100.0 & 4.7 & 0.0 \\
HuffPost & 96.9 & 96.9 & 97.7 & 3.8 & 0.0 \\
TweetTopic & 2.7 & 8.8 & 4.7 & 0.2 & 0.0 \\
Yelp & 100.0 & 100.0 & 100.0 & 5.0 & 0.0 \\
\bottomrule

\end{tabular}
\caption{Percentage of simulated pairs permitting attribution intervals
under the strict bootstrap-support screen, averaged across model cells.
Availability is not detection power or coverage. The screen is identical
at the 90\% and 95\% interval levels.}
\label{tab:boundary}
\end{table}

Table~\ref{tab:boundary} separates availability from correctness of an
interval once it is available. The strict screen permits intervals for
almost all regular Amazon and Yelp scenarios, and approximately 97\%
of regular HuffPost pairs. In contrast, TweetTopic availability is only
2.7\% for prior-only, 8.8\% for conditional-only, and 4.7\% for mixed shift.
For rare source classes, availability is at most about 5\% in these cells;
for absent source classes it is zero.

Sparse classes can therefore make attribution uncertain even when aggregate
accuracy change is estimable. The strict rule is intentionally conservative:
failure is a limitation of this estimator and interval screen, not evidence
that all class-level attribution is impossible. Larger samples, alternative
estimands, or explicit modeling assumptions would be needed.

Conditional coverage also needs care. At the nominal 95\% level, TweetTopic
prior-only intervals were available in only 7/200 simulated pairs for
Llama 3.1 8B, 4/200 for Qwen 2.5 14B, and 5/200 for Qwen 2.5 7B.
For each component, these intervals covered the true value in 6/7, 3/4,
and 4/5 cases, respectively. These small counts do not support a reliable
coverage assessment. The two components use the same simulated pairs and
must not be counted as independent replications. We do not claim
well-calibrated attribution coverage for sparse TweetTopic classes. Neither unavailable
intervals nor conditional coverage should be silently discarded or treated
as successful detections.

\subsection{A label-validity caveat}\label{sec:audit}
A completed, blinded human audit covered 200 tweets from the same two
TweetTopic evaluation pools: 160 randomly sampled items and 40 deliberately
enriched disagreement items. Two annotators independently rated all items;
a third rated only the 83 cases with disagreement or missing labels.
At least two matching topic labels resolved 187 items, leaving 13 unresolved.
Human majority labels are not definitive ground truth.

On the resolved random subset (76 earlier and 73 later items), the Llama
3.1 8B accuracy change is $-10.2$ points using original labels and $-12.9$
using human-supported labels. Qwen 2.5 7B changes from $-12.3$ to $-2.6$
points. The Qwen human-labelled interval includes zero; excluding items
flagged ambiguous makes the human-labelled intervals include zero for
both models. This matched-subset check uses the original-prompt predictions,
not the complete prompt panel of Table~\ref{tab:panels}. No corresponding
human-audit result is available for Qwen 2.5 14B.
The observed panel-wide drop is thus not sufficient to establish robust
degradation across label interpretations. Detailed adjudication and
label-sensitivity analyses are outside this focused report.

\section{Practical interpretation}
For a temporal comparison, we recommend reporting absolute source and target
performance alongside the DRS, class proportions and recalls, the explicit
decomposition path, and uncertainty that respects shared items across prompts.
Unsupported attribution should be marked unavailable rather than repaired
with unreported assumptions.

These checks do not imply an effective correction policy. Completed
exploratory TweetTopic posterior experiments did not establish improvement
from BBSE over source recalibration. Across six target windows per model,
the mean BBSE accuracy gains relative to recalibration were $-1.33$ percentage
points for Llama 3.1 8B and $-0.73$ points for Qwen 2.5 7B;
all 12 pointwise 95\% full-pipeline bootstrap intervals included zero.
These means summarize windows, not independent replications, and are not
the results of the separate decision-policy benchmark.
In that benchmark, the decomposition-guided policy always selected
recalibration and showed no incremental gain. This negative result
qualifies the scope of our diagnostic contribution. First-token top-20
scores used in that separate experiment are truncated class-score
approximations, not full sequence posteriors. We do not claim intervention
benefit or an accuracy upper bound from a gold-prior adjustment.

Wider chronological analyses are exploratory and involve many related
comparisons. The pointwise table in this report is not a substitute for
paper-wide multiplicity control. Nor do simulated prior-only changes
validate a label-shift assumption in natural data.

\section{Limitations and responsible reporting}
The decomposition is established and exact where recalls are supported;
its identity alone is not an empirical discovery. Our contribution is the
bounded evaluation of its interpretation and limitations in existing
zero-shot language-model experiments.
The controlled attribution experiments are not a presentation of decomposition
estimates for every observed natural-drift panel. Detailed natural-panel
decompositions, alternatives to the strict support rule, a per-prompt appendix,
and broader related-work comparisons are reserved for a strengthened version.
The current report therefore makes no claim to a complete natural-drift
attribution benchmark.

All four datasets were inspected during development. No independent
confirmatory dataset result is included, and no hypothesis was preregistered
for these natural-drift comparisons. The chosen time windows and classes
restrict what can be generalized. Prompt panels are small, and prompt
generation, dataset selection, and model selection uncertainty are not
propagated by an item bootstrap.

Temporal performance differences are not demonstrations of post-training
adaptation. Model training-data overlap, exact historical model binaries,
hardware and runtime behavior are not fully established by model tags.
Amazon legacy provenance prevents a complete invalid-output audit.
Rating labels conflate sentiment wording with numerical user ratings, while
topic labels can be ambiguous or outside the chosen taxonomy.

Some review pools may share users or businesses across time; dependence and
cluster-level uncertainty are not modeled. The strict support screen loses
most rare-class intervals, and conditioning on availability can select
easier cases. Bootstrap intervals are approximate and pointwise unless
explicitly identified as within-cell prompt bands.

The brief human-audit check covers only two TweetTopic pools, cannot validate
the other datasets, and does not establish the true error rate of the
original labels. It also does not revalidate the full decomposition under
human labels. Independent annotator judgments are an assumption of the
reported audit, not something inferred from spreadsheet contents.

We report aggregate results, not identifiable review or tweet text.
Dataset access and redistribution remain subject to their respective
terms. The accompanying evidence files contain aggregate analysis results
only, not a redistribution of the underlying corpora.

\section{Conclusion}
An accuracy ratio such as the DRS describes relative change but does not identify why it
occurred or establish absolute usefulness. Applying an established
composition/within-class decomposition makes the weighting explicit, while
fixed-panel prompt inference and controlled support checks expose limits
that the ratio alone hides. The observed TweetTopic drops are prompt-panel
consistent under dataset labels but not uniformly robust to human-label
sensitivity. A diagnostic account should report these boundaries rather
than promote a single score as a universal measure of temporal robustness.

\end{document}